# A Multi-Agent Prover–Verifier Framework for Root Cause Analysis in Semiconductor Manufacturing

Koushik Ghosh[1], Avishek Arora[1], Crispin Velez[1], Neelima Reddy[1], Hafizul Adli Bin Juraimi[2], and Jinhua Ding[2]

[1]Google, [2]Micron Technology

**Abstract**

Root Cause Analysis (RCA) in semiconductor manufacturing is a complex, time-critical process: engineers must trace a downstream yield or metrology excursion back to the upstream tool and sensor that caused it, across many process steps and large volumes of equipment telemetry. Single-pass Large Language Models (LLMs) can reason over such data, but they are prone to logical hallucinations during multi-step reasoning, degrade when long telemetry fills their context, and cannot verify their own conclusions.

This paper introduces a Multi-Agent Prover–Verifier Framework for automated RCA, inspired by interactive proof systems and built with the Google Agent Development Kit (ADK). A Prover agent formulates a root-cause hypothesis from equipment telemetry and checks it with code it generates and executes. An independent Verifier agent re-tests the hypothesis against the raw telemetry with deterministic statistical tools—ANOVA, control charts, correlation analysis and chi-square tests—and classifies it as Accept, Reject or Challenge, returning challenged hypotheses to the Prover for refinement. We evaluate the framework on a synthetic dataset of 1,000 lots (25,000 wafers) across seven process steps and 55 equipment sensors, using 1,000 ground-truth RCA cases (182 of them with an injected root cause) that cover the benchmark failure scenarios. With Gemini 3.1 Pro as both Prover and Verifier, the framework is correct on 99.2% of the 1,000 cases for the tool and 98.9% for the sensor, with no false alarms on the 818 nominal lots. In the 182 cases with an injected root cause, it identifies the faulty tool in 95.6% and the faulty sensor in 94.0%, compared with 94.5% and 87.9% for the same model as a single-pass baseline. Gemini 3.5 Flash reaches 94.0% and 70.9% (single-pass: 91.8% and 56.6%), and Gemma 4 reaches 61.5% and 51.6% (single-pass: 41.8% and 38.5%). Every conclusion is recorded with the Verifier’s test outputs, giving process engineers an auditable trail to review before acting.

## 1 Introduction

Semiconductor manufacturing is among the most data-dense and operationally sensitive engineering environments [1–3]. As fabrication processes rapidly scale to advanced nodes and heterogeneous chiplet integrations become the industry standard, the volume and complexity of defect data have grown rapidly. When a production line experiences a disruption or a batch of wafers fails quality assurance, the ensuing Root Cause Analysis (RCA) is time-critical. Historically, it has relied on failure-analysis engineers manually working through thousands of highly technical, unstructured defect reports, multi-modal equipment telemetry logs, and maintenance histories to isolate the origin of a failure.

The integration of artificial intelligence (AI) into this domain has transitioned through several distinct architectural phases. Initial diagnostic systems utilized static rule-based frameworks and automated Statistical Process Control (SPC) [4, 5]. While effective for flag-based anomalies, these approaches rapidly proved insufficient for handling the highly unstructured, free-text nature of modern defect narratives. The subsequent era introduced traditional machine learning algorithms and classical deep learning neural networks [6, 7, 16]. These models work well on structured data but struggle with the long-range context of dense technical text. Most recently, LLM-based agents have been applied to root cause analysis in cloud operations, where tool-augmented agents improve on single-pass prompting [10] but still show systematic reasoning failures [11]. As semiconductor manufacturing moves toward more autonomous quality control, single-pass LLM approaches have three limitations that make them hard to trust in production loops:

- **Logical Hallucinations:** The tendency to generate spurious correlations during multi-step reasoning chains.
- **Attention Dilution:** Performance degradation when processing massive, multi-modal context windows containing hours of sensor telemetry alongside text.
- **Intrinsic Blindness:** A systemic inability to natively verify or audit their own diagnostic conclusions before output generation.

Furthermore, optimizing these models purely for final-answer correctness can make their reasoning harder for humans to check, and restoring that legibility costs some accuracy—a trade-off known as the “legibility tax” [15]. This matters when engineers must sign off on costly operational decisions.

To address these fundamental limitations, this paper replaces single-pass classification with structured deliberation between two agent roles. We introduce a Multi-Agent Prover–Verifier Framework for semiconductor RCA. Built with Gemini models and the Google Agent Development Kit (ADK), the framework turns each diagnosis into a checkable record of hypotheses and statistical tests. By separating hypothesis generation (the Prover) from independent statistical verification (the Verifier), taking the prover–verifier structure of interactive proofs as its design inspiration, it produces conclusions that an engineer can audit against the recorded statistical tests before acting. We evaluate the framework on structured wafer-level telemetry, chamber-routing identifiers and metrology from a synthetic dataset; free-text maintenance records and raw sensor waveforms are outside the evaluated scope.

# 2 Related Work

## 2.1 Data-Driven RCA in Manufacturing

Historically, yield analysis relied on Advanced Process Control (APC) and Fault Detection and Classification (FDC) systems to monitor equipment sensor data like voltage and chamber temperatures [4, 5]. Deep learning (DL) has since been adopted, including Convolutional Neural Networks (CNNs) for defect classification and Long Short-Term Memory (LSTM) networks for tracking sequential fault propagation [6, 7]. Multivariate SPC and FDC methods [4] and cross-process attribution and data-mining methods [2, 8, 9] work directly on structured telemetry of the kind evaluated here, but they return scores or rankings and leave the engineer to assemble the explanation and its evidence. This is the gap this work addresses.

## 2.2 LLM Reasoning Failures

Single-pass LLMs have clear limitations for RCA. Riddell et al. [11] identified 16 distinct types of reasoning failure in LLM-based RCA of cloud systems, such as “fabricated evidence” and “spurious causal attribution”. These models frequently struggle with multi-hop fault propagation, erroneously attributing causality to downstream alerts rather than tracing cascading failures to their true origins, motivating tool-augmented and agentic alternatives in complex operational domains [10, 12].

## 2.3 Interactive Proof Theory

The proposed framework relies on a Prover–Verifier dynamic originating from interactive proof theory

[13], which has recently been extended to agents built from neural networks [17]. In this paradigm, a “Prover” defends a hypothesis through checkable sub-claims, while a “Verifier” issues targeted challenges; Sedoc et al. apply this protocol to selective prediction with LLMs [14]. Training a prover so that its solutions can be checked makes its reasoning more legible to smaller models and to humans, but costs some accuracy—the legibility tax [15]—which decoupled prover–verifier games aim to reduce [18]. Unlike formal interactive proofs [13] and trained prover–verifier games [15, 17, 18], our framework involves no training and gives no soundness guarantee: one frozen LLM fills both roles at inference time, in the manner of Sedoc et al. [14], and the reliability of a verdict is bounded by that model’s ability to choose and interpret the statistical tests.

# 3 Problem Definition

## 3.1 The Challenge of Upstream Traceability

Semiconductor manufacturing is characterized by extreme complexity, often involving hundreds of sequential process steps across highly specialized equipment (e.g., photolithography, etching, deposition). When a wafer anomaly or yield degradation is detected downstream—often during metrology or final electrical testing—identifying the exact upstream root cause presents a massive combinatorial search problem.

The time lag between an equipment malfunction (the root cause) and the detection of its symptom (the defect) can span days or weeks. During this window, wafers are processed through multiple tools, each generating gigabytes of multivariate sensor data, maintenance logs, and fault codes. Consequently, mapping a downstream symptom to a specific upstream tool degradation or parameter drift requires navigating highly noisy, siloed, and heterogeneous data streams.

## 3.2 Problem Formulation for RCA Task

We can formally define the manufacturing process as a chronological sequence of steps $M = (s_1, s_2, \ldots, s_n)$. Each test case is one lot of 25 wafers, with equipment telemetry for every step, chamber-routing identifiers, and downstream metrology and electrical-test measurements. The task is to decide whether the lot contains a root cause and, if so, to name it. The output space therefore includes None (no root cause), a faulty tool and sensor at a single step, or a composite label covering two steps when the cause is a joint drift or a chamber-routing interaction.

When a lot does contain an anomaly $A$, detected at step $s_k$, the root cause is the upstream equipment state or event $E_i$ at an earlier step $s_i$ ($i < k$) that caused it, or a combination of such events at two earlier steps.

The search space for $E_i$ is defined by:

1. **Equipment Sensor Data:** Temperature, pressure, gas-flow and power readings from each tool, summarized per wafer in this benchmark.
2. **Contextual Logs:** Unstructured or semi-structured data including maintenance records, alarm logs, and shift handover notes, supported by the architecture but not evaluated.
3. **Process Dependencies:** The cross-tool interactions where a minor deviation in an upstream tool (e.g., a slight over-etch) is exacerbated by a downstream tool.

## 3.3 Limitations of Existing Methods

Traditional approaches to RCA in this domain fail to scale with modern fabrication complexity:

- **Rule-Based Systems and Statistical Process Control (SPC):** These rely on predefined thresholds, univariate control limits and known failure modes, so they miss novel anomalies and joint sub-threshold drifts across tools.
- **Traditional Machine Learning:** While effective at anomaly detection, standard predictive models act as “black boxes” and lack the logical reasoning capabilities required to explain *why* a specific upstream event caused a downstream defect.

- **Standard Large Language Models (LLMs):** LLMs are good at parsing logs and drawing inferences, but used alone for semiconductor RCA they can hallucinate. Without a grounding mechanism, an LLM might propose a mathematically or physically impossible root cause, eroding operator trust.

### 3.4 Problem Formulation for Prover–Verifier Architecture

To overcome these limitations, the RCA problem must be reframed from a static classification task into a dynamic, hypothesis-driven reasoning process.

The system must be capable of:

1. **Hypothesis Generation:** Proposing candidate upstream failure mechanisms from downstream symptoms.
2. **Rigorous Validation:** Cross-referencing these proposals against ground-truth fab data (sensor readings, physics-based constraints) to confirm or refute them.

Therefore, the core problem is to design an automated framework that combines the inferential reasoning of LLMs with deterministic statistical validation. This necessitates a decoupled multi-agent architecture where a **Prover agent** autonomously formulates and defends root-cause hypotheses, while an independent **Verifier agent** acts as a strict programmatic check, grounding the Prover’s outputs in verifiable process realities before presenting a final conclusion to the process engineer.

## 4 Methodology

The architecture utilizes a decoupled multi-agent system where a Prover agent formulates root-cause hypotheses and a Verifier agent acts as a strict programmatic check. Figure 1 shows the overall architecture.

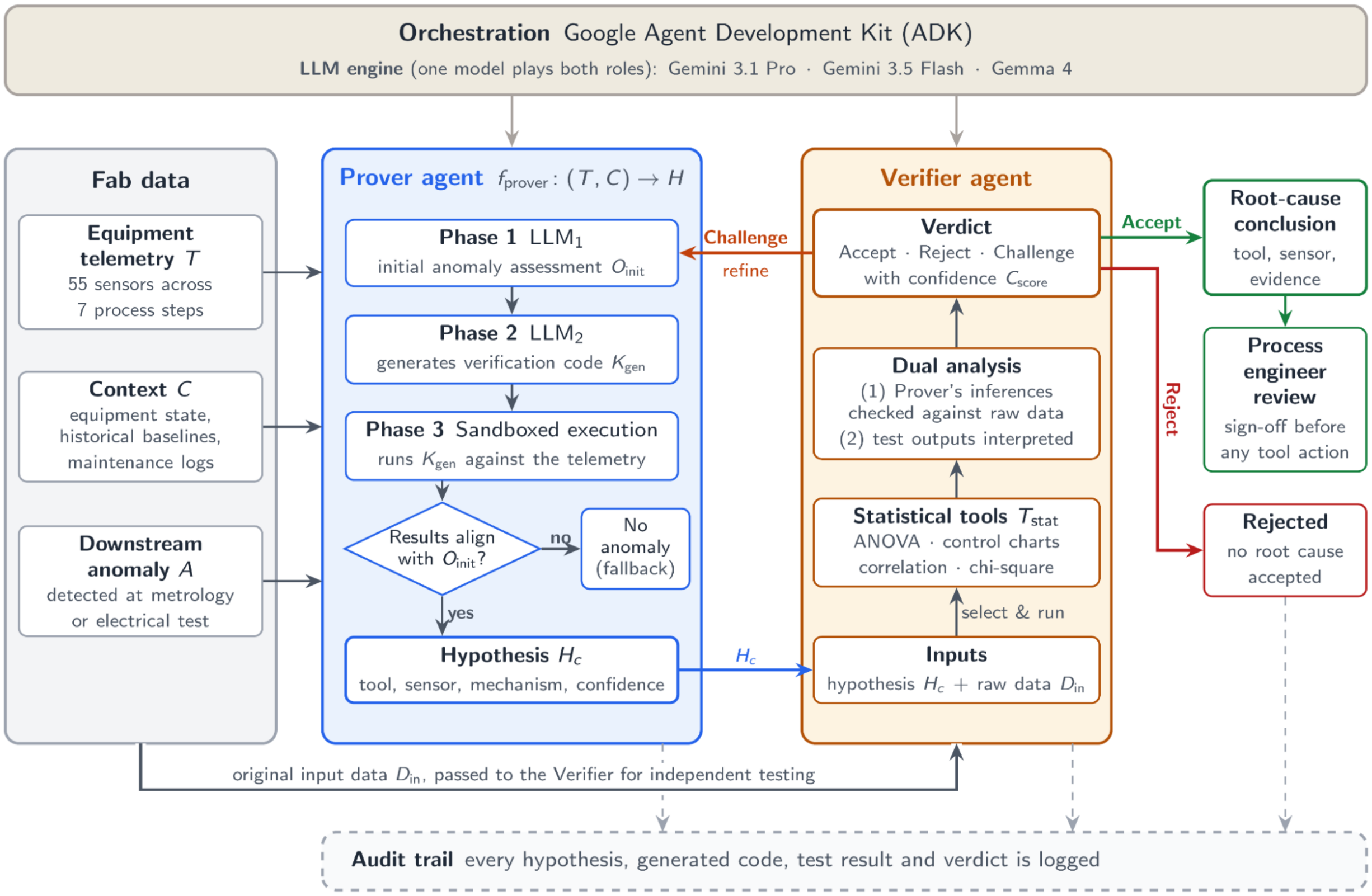

**Figure 1:** Architecture of the Multi-Agent Prover–Verifier framework. The Prover proposes a root-cause hypothesis $H_c$ and checks it with code it generates and executes. The Verifier re-tests $H_c$ against the original input data $D_{\text{in}}$ with deterministic statistical tools and returns Accept, Reject or Challenge; a Challenge sends the hypothesis back to the Prover for refinement. Accepted conclusions go to a process engineer for review, and every step is logged in an audit trail.

## 4.1 The Prover Agent

The primary objective of the Prover Agent is to analyze equipment conditions and formulate a hypothesis about any anomaly, backed by statistics computed from the telemetry. To achieve high reliability and mitigate hallucination, the Prover Agent employs a three-phase Large Language Model (LLM) pipeline: initial hypothesis generation, generation of verification code, and sandboxed execution of that code.

Let $T$ represent the structured telemetry data and $C$ denote the contextual metadata (e.g., equipment state, historical baselines, and maintenance logs). The Prover Agent defines a mapping function $f_{\text{prover}}: (T, C) \rightarrow H$, where the output $H$ is a structured hypothesis tuple.

---

**Algorithm 1** Three-Phase Prover Agent Execution

---

**Require:** Telemetry $T$, equipment context $C$

**Phase 1:** $\text{LLM}_1$ generates an initial anomaly assessment $O_{\text{init}}$.

**Phase 2:** $\text{LLM}_2$ generates code $K_{\text{gen}}$ based on $O_{\text{init}}$ to test against telemetry.

**Phase 3:** Execute $K_{\text{gen}}$ securely.

**if** the results align with $O_{\text{init}}$ **then**

  Extract anomaly status and confidence.

**else**

  Fall back to a conservative “No Anomaly” (None) status.

**end if**

---

## 4.2 The Verifier Agent

The Verifier Agent bridges the gap between Large Language Model (LLM) reasoning and empirical statistical validation. It ingests the candidate hypothesis ($H_c = H$) generated by the Prover, the original semiconductor input data ($D_{\text{in}} = (T, C)$) analyzed by the Prover, and then subjects them to independent testing.

To prevent LLM hallucination and ensure deterministic validation, the Verifier utilizes a suite of deterministic statistical tools ($T_{\text{stat}}$), such as ANOVA, control charts, correlation coefficients, and chi-square tests. Upon executing the appropriate tool, the Verifier conducts a dual-analysis:

1. **Prover Data Analysis:** Evaluating whether the Prover’s initial logical inferences align with the raw input data.
2. **Tool Result Analysis:** Interpreting the empirical outputs (e.g., $p$-values, variance) from the statistical tests.

Based on these analyses, the Verifier outputs a Confidence Score ($C_{\text{score}}$) and classifies the hypothesis into one of three distinct resolution states: Accept, Reject, or Challenge.

**Algorithm 2** Tri-State Verifier Execution

**Require:** Candidate hypothesis $H_c$, input data $D_{\text{in}}$

1: **Step 1:** Extract parameters from the candidate hypothesis.

2: **Step 2:** Select and execute an empirical statistical tool from $T_{\text{stat}}$ against raw data.

3: **Step 3:** Perform a dual-analysis of the Prover’s logic and the tool results.

4: **Step 4:** Output a confidence score $C_{\text{score}}$ and a resolution state: *Accept*, *Reject*, or *Challenge* (routing back to the Prover for refinement).

When the Verifier outputs a Challenge resolution, its structured statistical critique—including the executed tool name, test statistic, $p$-value, and reasoning—is appended to the equipment context $C$, and the Prover Agent is re-invoked for iterative refinement up to a maximum of $N_{\text{max}} = 3$ deliberation rounds. If the Verifier outputs Accept, deliberation terminates and the verified hypothesis is recorded in the engineer’s audit trail. If the Verifier outputs Reject (indicating that the empirical telemetry directly contradicts the candidate hypothesis) or if $N_{\text{max}}$ rounds elapse without an Accept decision, deliberation terminates without accepting a root cause and defaults to a conservative “No Anomaly” (None) prediction, flagged for manual review.

# 5 Experimental Setup

## 5.1 Synthetic Dataset and Simulation Profile

To evaluate the proposed Multi-Agent Prover–Verifier Framework under realistic operational conditions, a highly heterogeneous and high-dimensional synthetic semiconductor manufacturing dataset was constructed. The dataset simulates a next-generation advanced node fabrication line, where individual wafers traverse a chronological sequence of complex chemical and physical steps.

The simulated line incorporates five primary process areas (core unit operations):

1. Photolithography
2. Etching
3. Chemical Vapor Deposition (CVD)
4. Chemical Mechanical Planarization (CMP)
5. Ion Implantation

- **Population:** 1,000 lots, 25,000 wafers.
- **Telemetry:** 41 core continuous equipment sensor variables across the five core unit operations (Tables 2–6), extended with 14 continuous sensors and 2 categorical chamber-routing identifiers covering Wet Etch, Physical Vapor Deposition and the benchmark scenarios (Table 7), plus 10 downstream metrology and electrical-test measurements per wafer (Table 8).
- **Fault Profile:** 18.2% of lots (182 lots, 4,550 wafers) carry an injected root cause: 173 lots with single-operation process drifts across the five core unit operations and 9 lots with the multi-variable benchmark scenarios of Appendix B. The remaining 81.8% of lots (818 lots, 20,450 wafers) were processed under nominal conditions.

While the Prover–Verifier architecture can ingest both structured telemetry and unstructured contextual records such as maintenance notes and defect narratives, this benchmark evaluates structured equipment telemetry, chamber-routing identifiers, inline metrology and electrical-test measurements, and a structured process-flow description, so that every ground-truth root cause is deterministic and auditable; evaluation on free-text fab logs is left to future work. Figure 2 summarizes the composition of the dataset.

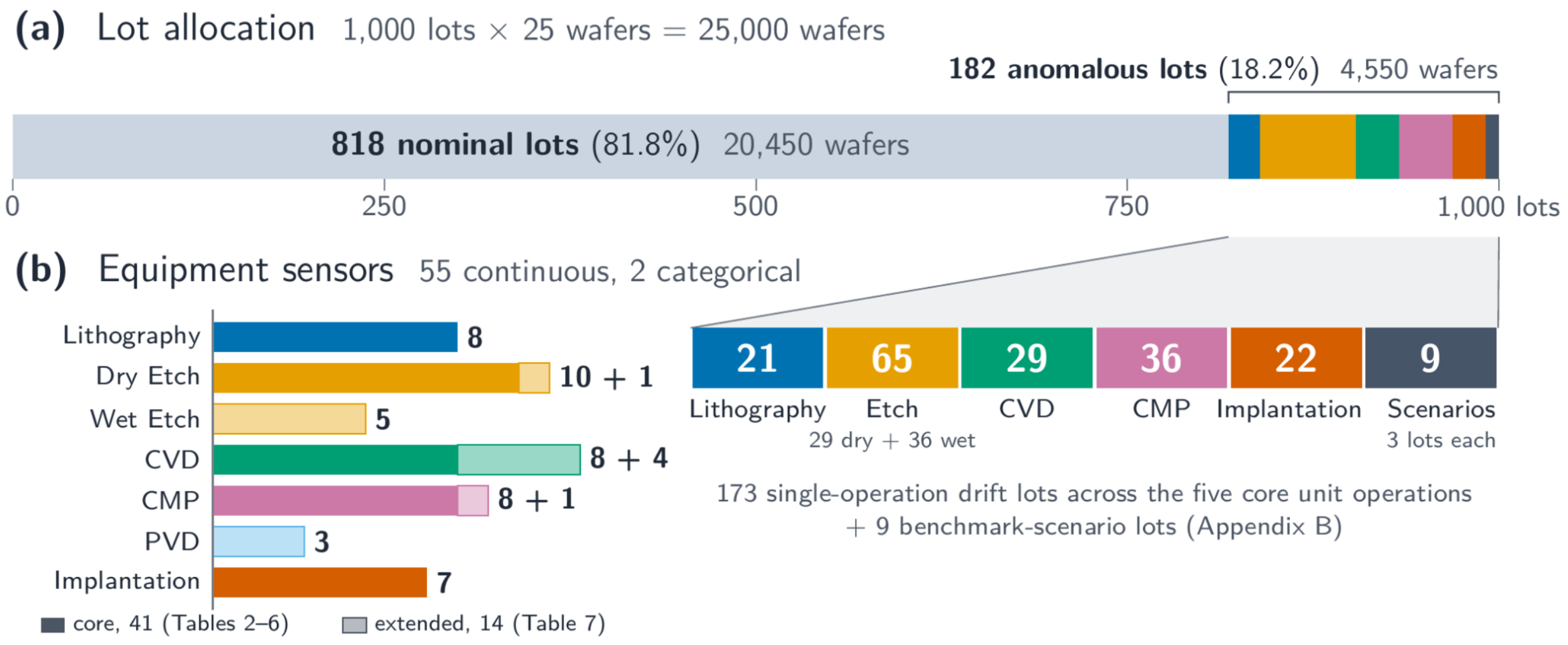

**Figure 2:** Composition of the synthetic dataset. (a) 818 of the 1,000 lots run under nominal conditions; the 182 anomalous lots comprise 173 single-operation drifts across the five core unit operations and 9 benchmark-scenario lots (Appendix B). (b) The 55 continuous equipment sensors by process step: 41 core sensors (Appendix A, Tables 2–6) and 14 extended sensors (Table 7); the 2 categorical chamber-routing identifiers are not shown.

## 5.2 Production Deployment Considerations

Transitioning an autonomous multi-agent RCA framework from synthetic benchmarks to high-volume manufacturing (HVM) fabrication environments introduces two primary operational requirements:

- **Permissioning and Access Control:** Semiconductor telemetry, recipe setpoints, and maintenance logs represent highly sensitive intellectual property segmented across vendor silos. Production deployment requires strict role-based access control (RBAC) and isolated, read-only execution sandboxes so that the Prover’s dynamically generated verification code can query time-series historians without risking unauthorized recipe modification or cross-module data leakage.
- **Governance and Observability:** Because fab engineers must audit every root-cause recommendation before initiating tool downtime, every cycle of Prover hypothesis generation and Verifier statistical testing must be logged in an immutable trace. Continuous observability metrics—tracking verifier rejection rates, statistical test $p$-values, and multi-turn convergence latency—are essential to detect model drift and maintain operator trust.

## 5.3 Evaluation Protocol

We evaluate all 1,000 lots of the synthetic dataset, each of which is one test case. The 818 nominal lots have the None (No Anomaly) class as ground truth for both tool and sensor; the other 182 lots contain an injected fault, and their ground truth records the faulty tool and sensor injected by the simulator, covering the failure scenarios described in Appendix B. Every model runs the same Prover–Verifier pipeline on the same 1,000 cases, with one model filling both the Prover and Verifier roles. The ground truth is used only after a run finishes, to score it; neither agent sees it. Every run ends with a prediction: either a faulty tool and sensor, or No Anomaly. On a nominal lot, a No Anomaly prediction is correct and any predicted fault is incorrect; on an anomalous lot, a prediction is correct only if it names the faulty tool (for tool accuracy) or the faulty sensor (for localization accuracy). For the multi-variable benchmark scenarios, the ground truth stores one composite label per lot: in Scenario 1, the Dry Etch tool label and its single sensor (Dry Etch temperature ramp rate); in Scenario 2, the joint CVD–CMP tool label and the joint sensor pair (CVD ellipsometry thickness and CMP slurry flow rate); in Scenario 3, the chamber-interaction tool label (the CVD Chamber B mass flow controller, triggered by Etch Chamber 3) and its single sensor (CVD Chamber B silane flow). A prediction for these lots is correct only if it matches the composite label. All 1,000 cases count toward both metrics.

As a baseline, each model is also run as a single-pass LLM on the same 1,000 cases, without the Prover–Verifier loop, and scored in the same way.

We report two metrics. Tool accuracy (TA@1) is the share of cases in which the system’s hypothesis names the correct tool. Localization accuracy (LA@1) is the share in which it names the correct sensor. The system returns one hypothesis per case, so only top-1 accuracy is reported. Both metrics are reported on all 1,000 lots and on the 182 anomalous lots.

# 6 Results

The performance of the Prover–Verifier framework across different LLM engines is summarized in Table 1.

**Table 1:** Root-cause tool and localization accuracy on 1,000 test cases (lots; 182 anomalous, 818 nominal). TA = Tool Accuracy; LA = Localization (Sensor) Accuracy. “All lots” counts a nominal lot as correct when the prediction is No Anomaly; “Anomalous lots” covers only the 182 lots with an injected fault. Each model fills both the Prover and Verifier roles.

| Model and configuration | Tool accuracy (TA@1): All lots | Localization accuracy (LA@1): All lots | Tool accuracy (TA@1): Anomalous lots | Localization accuracy (LA@1): Anomalous lots |
| --- | --- | --- | --- | --- |
| Gemini 3.1 Pro, Prover–Verifier | **99.2%** | **98.9%** | **95.6%** | **94.0%** |
| Gemini 3.5 Flash, Prover–Verifier | 98.9% | 94.7% | 94.0% | 70.9% |
| Gemma 4, Prover–Verifier | 92.2% | 90.4% | 61.5% | 51.6% |
| Gemini 3.1 Pro, single-pass baseline | 99.0% | 97.8% | 94.5% | 87.9% |
| Gemini 3.5 Flash, single-pass baseline | 98.5% | 92.1% | 91.8% | 56.6% |
| Gemma 4, single-pass baseline | 88.6% | 88.0% | 41.8% | 38.5% |

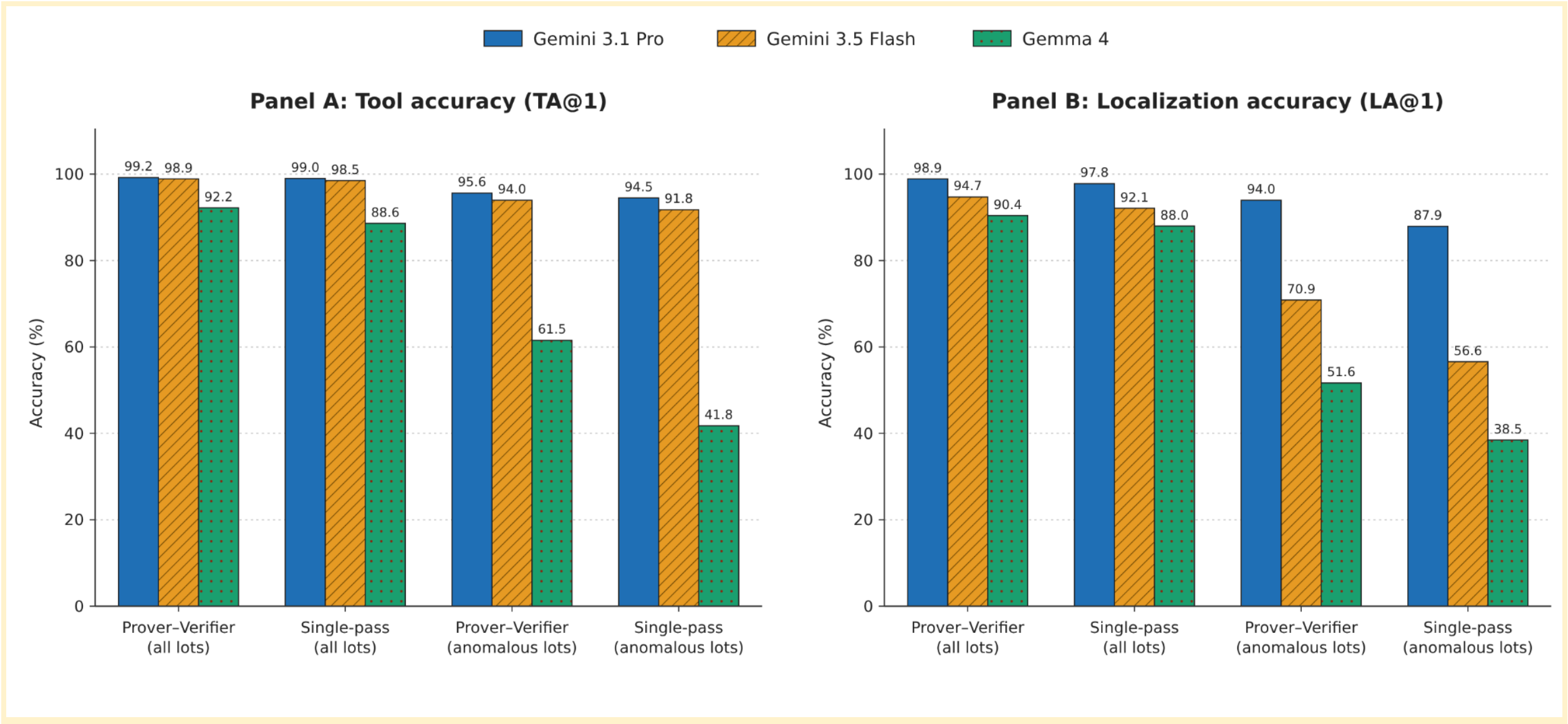

**Figure 3:** Tool accuracy (Panel A) and localization accuracy (Panel B) for Gemini 3.1 Pro, Gemini 3.5 Flash and Gemma 4, as Prover–Verifier and as a single-pass baseline. “All lots” covers the 1,000 test cases; “anomalous lots” covers the 182 lots with an injected fault. A system that always answered No Anomaly would score 81.8% on all lots and 0% on anomalous lots.

With Gemini 3.1 Pro in both roles, the framework was correct on 99.2% of the 1,000 cases for the tool and 98.9% for the sensor. Because 818 of the 1,000 lots are nominal, a system that always answered No Anomaly would already score 81.8% on both metrics, so we also report accuracy on the 182 anomalous lots (Table 1 and Figure 3). On these lots, Gemini 3.1 Pro identified the faulty tool in 95.6% of cases and the faulty sensor in 94.0%, compared with 94.5% and 87.9% for the same model as a single-pass baseline: 2 more lots for the tool and 11 more for the sensor. Gemini 3.5 Flash was within 3 lots of Gemini 3.1 Pro on tools (94.0%) but well behind on sensors (70.9%); the loop added 4 lots for the tool and 26 for the sensor over its single-pass baseline. Gemma 4 gained most on tool identification, rising from 41.8% to 61.5% (36 more lots), while its sensor accuracy rose from 38.5% to 51.6% (24 more lots). Both Gemini models labeled all 818 nominal lots correctly in both configurations, whereas Gemma 4 raised false alarms on 8 nominal lots in both configurations.

Limitations. The benchmark is synthetic, and its sensors are drawn independently from Gaussian distributions, which matches the assumptions of the statistical tests the Verifier uses. Only nine lots exercise the multi-variable scenarios, three per scenario, so aggregate accuracy mostly reflects single-operation drifts. The only baseline is an unassisted single-pass LLM: we do not separate the effect of code execution and statistical tools from the effect of the deliberation rounds, and we do not compare against tool-augmented single agents [10], multi-agent RCA systems [12] or multivariate SPC [4]. One model fills both roles, so the Prover and Verifier can share blind spots. The Verifier’s verdict is produced by the LLM from the test outputs, with no fixed significance threshold or multiple-testing correction. Each configuration was run once.

## 7 Conclusion

This paper introduced a Multi-Agent Prover–Verifier Framework for root cause analysis on structured semiconductor telemetry. On a synthetic 1,000-lot benchmark, adding the Prover–Verifier loop improved sensor localization on anomalous lots for all three models tested and improved tool identification most for the smallest model, Gemma 4, while tool identification changed little for the two Gemini models. Every conclusion is recorded with the statistical tests behind it, so a process engineer can audit it before acting. The evaluation is limited to synthetic, structured data and a single unassisted baseline; ablations of the loop’s components, classical multivariate baselines, and evaluation on real fab data and free-text records are left to future work.

# A Synthetic Data Generation

Real-world semiconductor fabrication data is highly proprietary, severely limiting the availability of open-source datasets for advanced AI research. To initially test the architecture without encountering data privacy constraints, an industry-inspired, high-dimensional synthetic dataset was engineered.

Semiconductor production is a fundamentally hierarchical enterprise. Wafers are not processed as isolated entities but are transported and processed in batches, commonly housed in Front Opening Unified Pods (FOUPs) designated as discrete lots. The physical stability of a process chamber is often maintained across a lot, meaning intra-lot variations are typically lower than inter-lot variations. To reflect this operational reality, the generation engine simulates a batch-level dispatching topography encompassing $N_{\text{lots}} = 1{,}000$ distinct production lots. Each lot contains an industry-standard volume of $N_{\text{wafers}} = 25$ wafers. This yields a comprehensive, high-dimensional multivariate wafer-level dataset comprising $N_{\text{total}} = 25{,}000$ individual wafer observations.

To rigorously benchmark the system’s susceptibility to false positives—a historic limitation of univariate statistical process control limits—the dataset enforces a strict, operationally realistic class imbalance. High-yield modern fabs are characterized by protracted periods of nominal, tightly controlled operation, punctuated only by sporadic equipment excursions. To model this, 818 of the 1,000 simulated lots (81.8%, 20,450 wafers) are processed under fully nominal, healthy conditions across all process steps.

The remaining 182 lots (18.2%, 4,550 wafers) carry an injected root cause. To ensure a comprehensive evaluation of the RCA framework across diverse physical and chemical domains, 173 of these lots contain single-operation process drifts spread across all five core unit operations, and 9 lots contain the multi-variable benchmark scenarios described in Appendix B. The 182 lots break down as follows:

- Photolithography (Immersion Scanner): 21 lots (exposure dose drift)
- Etching (Dry Plasma and Wet Chemical Etch): 65 lots (29 dry etch HBr gas-flow drifts and 36 wet etch HF-flow drifts)
- Chemical Vapor Deposition (CVD): 29 lots (silane gas-flow drift)
- Wafer Polishing / Chemical Mechanical Planarization (CMP): 36 lots (slurry flow-rate drift)
- Ion Implantation: 22 lots (beam current drift)
- Multi-variable benchmark scenarios (Appendix B): 9 lots (3 lots per scenario)

Because the nominal class dominates and the fault classes differ in size, the Prover agent cannot succeed by exploiting class priors and must rely on the telemetry data to diagnose the location and nature of the fault.

While the primary fault distribution is organized across these five core unit operations, the simulation taxonomy can be further subdivided at a granular sub-process level by separating Etching into Dry Etch and Wet Etch and incorporating Physical Vapor Deposition (PVD) as an additional downstream metallization step (yielding seven distinct process sub-areas when evaluating multi-step interconnect scenarios such as Scenario 2). The telemetry for these sub-areas, the chamber-routing identifiers and the downstream metrology used as response variables are listed in Tables 7 and 8.

## Formalization of Unit Operations and Nominal Telemetry Baselines

To ensure the synthetic dataset faithfully represents the multidimensional state space of a modern fabrication facility, the engine simulates 41 core continuous sensor variables (Tables 2–6), extended with 14 further continuous sensors and 2 categorical chamber-routing identifiers (Table 7). These variables represent the fundamental physics of the five core unit operations: Patterning, Subtractive Processing, Additive Processing, Mechanical Flattening, and Electrical Doping. Under nominal conditions (where the defect drift parameter $\delta = 0$), the telemetry values for each sensor $X$ are stochastically generated by sampling from Gaussian distributions centered around industry-standard physical baselines. This is formulated as $X_{\text{sensor}} \sim N(\mu, \sigma^2)$, where $\mu$ represents the optimal setpoint and $\sigma^2$ models standard sensor noise and acceptable minor process fluctuations. The selection of these specific baseline variables and their respective variances is deeply grounded in the operational physics of actual semiconductor processing equipment.

### Stage A: Photolithography (Immersion Scanner)

The photolithography stage dictates the foundational patterning fidelity of the integrated circuit. The simulator models an advanced immersion lithography scanner, capturing variables that are absolutely critical to maintaining optical proximity correction limits and layer-to-layer overlay accuracy. The primary baseline variables include:

**Table 2:** Lithography telemetry baselines.

| Lithography Telemetry Variable | Baseline Distribution | Physical Significance |
| --- | --- | --- |
| Exposure Dose | $N(30.0, 0.15^2)$ $mJ/cm^2$ | Determines photochemical reaction extent in photoresist. |
| Focus | $N(0.05, 0.002^2)$ $\mu m$ | Depth of focus margin; crucial for critical dimension uniformity. |
| Overlay (X, Y) | $N(0.0, 0.5^2)$ nm | Layer-to-layer alignment precision. |
| Wafer Stage Temperature | $N(22.0, 0.05^2)$ $^\circ C$ | Prevents localized thermal expansion during scanning. |
| Reticle Stage Speed | $N(600.0, 2.0^2)$ mm/s | Kinematic variable affecting dosage time. |
| Laser Pulse Energy | $N(15.5, 0.1^2)$ mJ | Excimer laser output consistency. |
| Lens Heating Compensation | $N(1.2, 0.05^2)$ nm | Dynamic optical correction for energy absorption. |

## Stage B: Etch (Inductively Coupled Plasma Etch System)

The subtractive etching process is modeled after an Inductively Coupled Plasma (ICP) reactor, specifically simulating the complex gas chemistries and electrical parameters necessary for highly anisotropic silicon etching. This chamber represents the most physically complex node in the simulated dataset.

**Table 3:** Etch telemetry baselines.

| Etch Telemetry Variable | Baseline Distribution | Physical Significance |
| --- | --- | --- |
| Gas Flow HBr | $N(300.0, 0.8^2)$ sccm | Primary etchant species for silicon removal. |
| Gas Flow $Cl_2$ | $N(40.0, 0.5^2)$ sccm | Secondary etchant to enhance reaction kinetics. |
| Gas Flow $O_2$ | $N(5.0, 0.1^2)$ sccm | Passivation gas to protect sidewalls. |
| Chamber Pressure | $N(15.0, 0.2^2)$ mTorr | Vacuum regime dictating mean free path of ions. |
| RF Top Power | $N(800.0, 3.0^2)$ W | Source power driving plasma ionization density. |
| RF Reflected Power | $N(5.0, 1.0^2)$ W | Proxy for impedance matching network efficiency. |
| ESC Temperature | $N(60.0, 0.5^2)$ $^\circ$C | Electrostatic chuck temperature controlling byproduct desorption. |
| Throttle Valve Angle | $N(45.5, 0.5^2)$ $^\circ$ | Mechanical control for closed-loop pressure regulation. |
| OES Intensity 405 nm | $N(250.0, 5.0^2)$ a.u. | Optical emission peak for secondary plasma constituents. |
| OES Intensity 520 nm | $N(580.0, 8.0^2)$ a.u. | Primary optical emission peak corresponding to HBr dissociation. |

## Stage C: Deposition (Plasma-Enhanced CVD System)

The Plasma-Enhanced Chemical Vapor Deposition (PECVD) process models the additive growth of dielectric films, such as silicon dioxide ($SiO_2$). This simulation relies heavily on standard silane ($SiH_4$) and nitrous oxide ($N_2O$) chemistries, which enable high deposition rates while maintaining structural film quality at relatively low substrate temperatures.

**Table 4:** CVD telemetry baselines.

| CVD Telemetry Variable | Baseline Distribution | Physical Significance |
| --- | --- | --- |
| Gas Flow $SiH_4$ | $N(200.0, 1.0^2)$ sccm | Primary silicon precursor for film growth. |
| Gas Flow $N_2O$ | $N(800.0, 3.0^2)$ sccm | Oxidizing agent for dielectric formation. |
| Heater Temp Zone 1 & 2 | $N(400.0, 0.8^2)$ $^\circ$C, $N(405.0, 0.8^2)$ $^\circ$C | Thermal energy driving surface mobility and reaction rates. |
| Chamber Pressure | $N(3.5, 0.05^2)$ Torr | Deposition pressure regime (higher than etch vacuum). |
| RF Power High Freq | $N(450.0, 2.0^2)$ W | Drives bulk precursor dissociation. |
| RF Power Low Freq | $N(150.0, 1.0^2)$ W | Controls ion bombardment for film densification. |
| Susceptor Spacing | $N(400.0, 0.5^2)$ mils | Gap between showerhead and wafer, affecting uniformity. |

## Stage D: Wafer Polishing / Planarization (CMP System)

Chemical Mechanical Planarization (CMP) is utilized to remove topography through highly complex tribological and chemical interactions at the wafer interface. The simulation captures the mechanical kinematics and fluid dynamics of the polishing process.

**Table 5:** CMP telemetry baselines.

| CMP Telemetry Variable | Baseline Distribution | Physical Significance |
| --- | --- | --- |
| Platen 1 Speed | $N(90.0, 0.5^2)$ rpm | Primary kinematic driver of Prestonian removal rate. |
| Carrier Speed | $N(85.0, 0.5^2)$ rpm | Secondary kinematic driver ensuring uniform coverage. |
| Retaining Ring Pressure | $N(6.5, 0.05^2)$ psi | Pneumatic control to prevent edge exclusion effects. |
| Zone 1 & 2 Pressures | $N(4.0, 0.05^2)$ psi, $N(4.2, 0.05^2)$ psi | Multi-zone downforce for profile flattening. |
| Slurry Flow Rate | $N(200.0, 1.5^2)$ mL/min | Delivery of chemical etchant and mechanical abrasives. |
| Motor Current | $N(12.5, 0.2^2)$ A | Real-time proxy for coefficient of friction. |
| Pad Temperature | $N(35.0, 0.3^2)$ $^\circ$C | Thermal indicator of polishing energy and pad state. |

## Stage E: Ion Implantation (High-Current Ion Implanter)

The fifth core unit operation simulates the electrical doping of the silicon lattice via high-energy ion beams, critical for forming transistor active regions.

**Table 6:** Implantation telemetry baselines.

| Implantation Telemetry Variable | Baseline Distribution | Physical Significance |
| --- | --- | --- |
| Beam Current | $N(15.0, 0.05^2)$ mA | Determines the total dopant dosage delivered to the substrate. |
| Beam Energy | $N(50.0, 0.1^2)$ keV | Dictates the penetration depth of the dopant profile. |
| Extraction Voltage | $N(7.0, 0.01^2)$ kV | Initial acceleration potential from the ion source. |
| Scan Speed | $N(120.0, 0.5^2)$ mm/s | Mechanical or electromagnetic sweeping rate for uniformity. |
| Source Arc Voltage | $N(45.0, 0.2^2)$ V | Sustains the plasma in the source chamber. |
| Faraday Cup Left & Right | $N(5.1, 0.05^2)$ V, $N(5.0, 0.05^2)$ V | Edge monitors ensuring beam parallelism and dosage uniformity. |

## Extended Telemetry, Chamber Routing and Downstream Metrology

Beyond the 41 core sensors in Tables 2–6, the generator emits the Wet Etch and PVD sub-process telemetry, the scenario-specific signals and the chamber-routing identifiers listed in Table 7, sampled under nominal conditions from the stated distributions. Each wafer also carries the ten downstream inline-metrology and electrical-test measurements in Table 8, which serve as response variables, together with its ground-truth root-cause tool and sensor labels. Table 8 reports empirical statistics over the nominal wafers.

**Table 7:** Extended telemetry and chamber-routing baselines.

| Telemetry Variable | Baseline Distribution | Physical Significance |
| --- | --- | --- |
| Dry Etch Temperature Ramp Rate | $N(2.0, 0.05^2)$ $^{\circ}$C/s | Electrostatic chuck heat-up rate; proxy for backside helium heat transfer. |
| Dry Etch Chamber | {1, 2, 3} (categorical) | Chamber routing identifier used in Scenario 3. |
| Wet Etch HF Flow | $N(150.0, 0.8^2)$ mL/min | Etchant delivery for residue and hardmask removal. |
| Wet Etch DIW Flow | $N(1000.0, 5.0^2)$ mL/min | Deionized-water rinse flow. |
| Wet Etch Chemical Temperature | $N(25.0, 0.1^2)$ $^{\circ}$C | Controls wet etch and clean rate. |
| Wet Etch Spin Speed | $N(800.0, 2.0^2)$ rpm | Wafer rotation for uniform chemical coverage. |
| Wet Etch Spray Pressure | $N(15.0, 0.15^2)$ psi | Spray delivery pressure. |
| CVD Ellipsometry Thickness | $N(200.0, 1.0^2)$ nm | Deposited film thickness (used in Scenario 2). |
| CVD Chamber | {A, B, C} (categorical) | Chamber routing identifier used in Scenario 3. |
| CVD Chamber A, B, C $SiH_4$ Flow (3 variables) | $N(200.0, 1.0^2)$ sccm if routed, 0 otherwise | Per-chamber silane mass-flow controller reading (Chamber B fails in Scenario 3). |
| CMP Down-Force Pressure | $N(3.0, 0.05^2)$ psi | Platen down-force; degrades with slurry flow in Scenario 2. |
| PVD Chamber Pressure | $N(2.5, 0.1^2)$ mTorr | Sputter process pressure. |
| PVD Sputter Power | $N(10.0, 0.2^2)$ kW | Sputter deposition power. |
| PVD Step Coverage | $N(98.0, 0.5^2)$ % | Metal coverage inside vias and trenches (used in Scenario 2). |

**Table 8:** Downstream metrology and electrical-test response variables (nominal wafers).

| Response Variable | Nominal Statistics | Physical Significance |
| --- | --- | --- |
| CD1 Center & Edge (post-lithography) | $N(14.5, 0.10^2)$ nm, $N(14.3, 0.10^2)$ nm | Critical dimension after patterning. |
| CD2 Center & Edge (post-etch) | $N(14.5, 0.11^2)$ nm, $N(14.3, 0.11^2)$ nm | Critical dimension after dry etch. |
| Film Thickness Center | $N(200.0, 1.2^2)$ nm | Post-deposition film thickness. |
| Inspection Defect Count | Mean 0.49 per wafer | Inline defect inspection count. |
| Leakage Current | $N(1.46, 0.15^2)$ nA | Electrical-test leakage. |
| Short-Circuit Count | Mean 0.03 per wafer | Electrical-test shorts. |
| Sheet Resistance | $N(1.50, 0.05^2)$ $\Omega$/sq | Metal line resistance (rises in Scenario 2). |
| Open-Circuit Failures | Mean 0.01 per wafer | Electrical-test opens (rise in Scenario 2). |

# B Diagnostic Benchmark Scenarios

To rigorously evaluate the multi-agent framework’s reasoning depth, we injected three highly complex, multi-variable anomaly scenarios into the synthetic dataset. These scenarios represent common but notoriously difficult failure modes in high-volume manufacturing (HVM) that cannot be resolved by monitoring univariate out-of-control (OOC) limits in isolation. Figure 4 sketches the causal structure of each scenario. Each scenario is injected into three lots (Scenario 1: L-3901 to L-3903; Scenario 2: L-3904 to L-3906; Scenario 3: L-3907 to L-3909), which form the nine benchmark-scenario lots of Appendix A; the signals they use are listed in Tables 7 and 8.

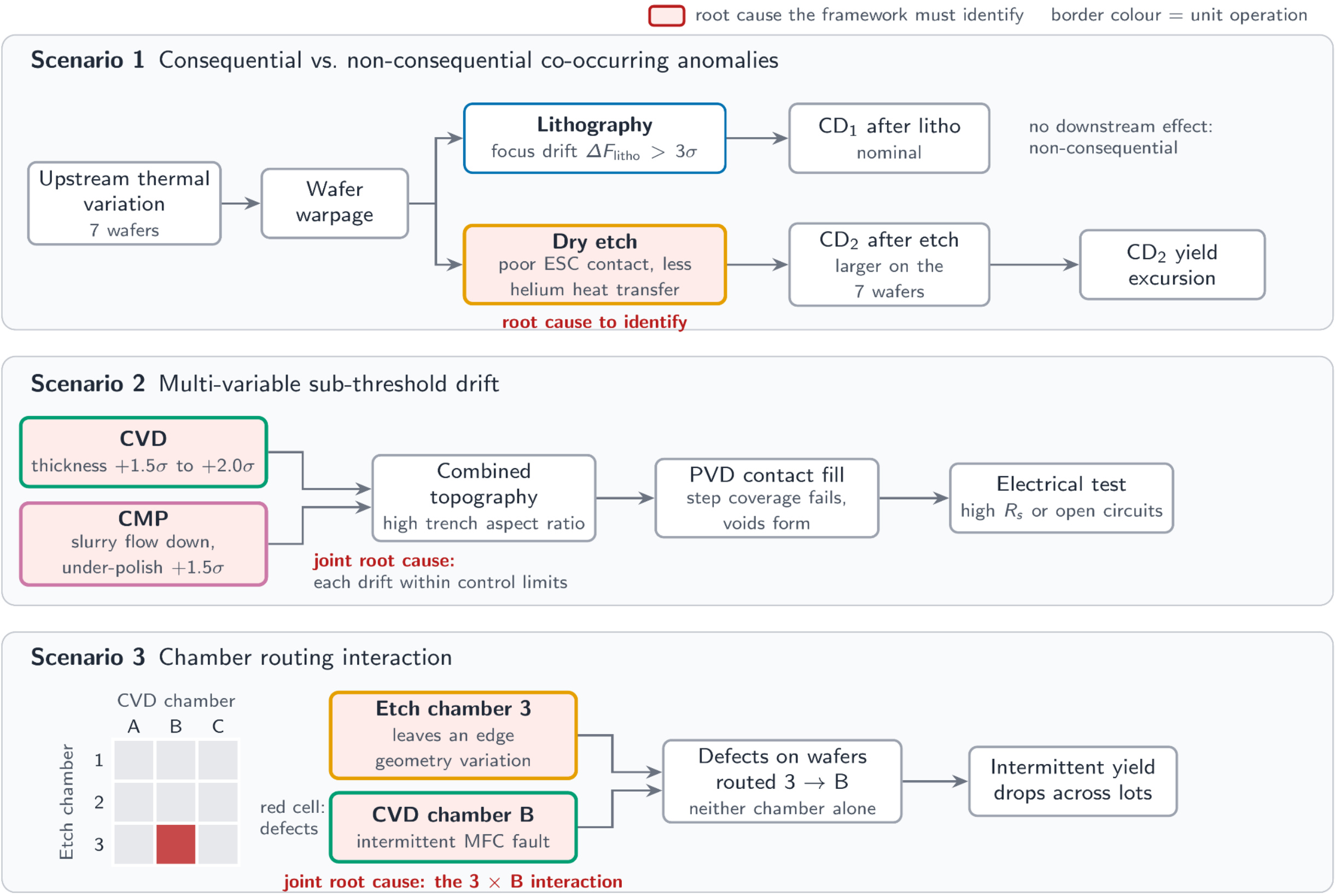

**Figure 4:** Schematic of the three diagnostic benchmark scenarios. Shaded boxes mark the root cause the framework must identify; border colors follow the unit-operation colors of Figure 2. The diagrams show the injected causal structure, not measured data.

## Scenario 1: Consequential vs. Non-Consequential Co-occurring Anomalies (Lithography vs. Dry Etch)

This scenario evaluates the framework’s ability to isolate false positives when an upstream disturbance propagates downstream, causing telemetry anomalies across multiple sequential tools where only one anomaly is physically consequential to the final yield.

- **Physical Mechanism:** An upstream thermal variation affects seven wafers, resulting in localized changes in wafer warpage. When these wafers traverse subsequent steps, the physical warpage impacts two processes:
    1. **Photolithography (Immersion Scanner):** The warpage induces a spatial shift in the Focus-Exposure Matrix (FEM), captured as a focus drift telemetry anomaly.

2. **Dry Etch (ICP Etch Reactor):** The physical warpage prevents a flat seal on the electrostatic chuck (ESC), resulting in poor backside contact and a localized reduction in helium heat transfer.
- **Telemetry and Metrology Data:**
   - **Lithography Telemetry:** Focus sensor data drifts anomalously by $\Delta F_{\text{litho}} > 3\sigma$.
   - **Etch Telemetry:** The electrostatic chuck temperature ramp-up rate, a proxy for backside helium heat transfer, $\Delta T_{\text{etch}}$, shows a slower thermal rate of change.
   - **Downstream Metrology:** Critical Dimension 1 ($\text{CD}_1$) measured post-lithography remains nominal. Critical Dimension 2 ($\text{CD}_2$) measured post-dry etch step shows a significant drift toward larger dimensions for the affected seven wafers.
- **Evaluation Objective:** The Prover must analyze the co-occurrence of the lithography focus anomaly and the dry etch thermal anomaly on the exact same seven wafers. The Verifier must correlate the nominal $\text{CD}_1$ data with the anomalous $\text{CD}_2$ data to deduce that the lithography FEM shift was non-consequential (or corrected by self-limiting exposure margins), whereas the dry etch thermal shift was the actual, consequential root cause of the $\text{CD}_2$ yield excursion.

### Scenario 2: Multi-Variable Sub-Threshold Drift (CVD/CMP/PVD Synergy)

This scenario tests the framework’s capability to analyze multivariate drifts where no individual tool parameter violates independent SPC limits, but their joint physical interaction causes a catastrophic downstream electrical failure.

- **Physical Mechanism:** High sheet resistance ($R_s$) or open-circuit failures are observed during parametric E-test post-Physical Vapor Deposition (PVD) metal contact fill. The true root cause is a marginal process drift in two prior steps:
   1. **Chemical Vapor Deposition (CVD):** The deposition thickness drifts toward the upper spec limit ($+1.5\sigma$ to $+2.0\sigma$).
   2. **Chemical Mechanical Planarization (CMP):** The polishing step experiences a subtle slurry flow rate degradation, leading to systematic under-polishing ($+1.5\sigma$ thickness remaining).
- **The Combo Effect:** Individually, both CVD and CMP operate within nominal control limits (no green-to-red transitions). However, the combined thickness topography exceeds the critical threshold, creating an aggressive trench aspect ratio that makes uniform PVD step-coverage physically impossible, leading to void formation.
- **Telemetry and Metrology Data:**
   - **CVD Telemetry:** Ellipsometry thickness data showing a slow, sub-OOC upward trend.
   - **CMP Telemetry:** Motor current ($I_{\text{CMP}}$) and slurry flow rate ($Q_{\text{slurry}}$) showing subtle downward variations within safe zones.
   - **PVD Telemetry:** Step-coverage parameters ($\eta_{\text{PVD}}$) showing marginal fluctuations.
   - **E-Test Metrology:** $R_s$ outlier clusters or open-circuit failure flags.
- **Evaluation Objective:** The framework must successfully bypass univariate rule checks. The Prover must correlate the marginal CVD thickness drift with the CMP under-polishing signatures and formulate the joint hypothesis that $\text{CVD}_{\text{high}} + \text{CMP}_{\text{low polish}} \rightarrow \text{PVD}_{\text{failure}}$, demonstrating the multi-agent capacity for multivariate physical reasoning.

### Scenario 3: Multi-Tool Spatiotemporal Routing Interactions (The “Needle-in-a-Haystack” Problem)

This scenario challenges the framework’s ability to handle highly localized, chamber-specific intermittent yield drop anomalies that only manifest when wafers follow a specific, multi-tool path through the fab.

- **Physical Mechanism:** Intermittent yield drops occur in the three Scenario 3 lots. The physical root cause is a failing Mass Flow Controller (MFC) on Chamber B of a multi-chamber CVD tool.

However, this failure only triggers defect generation on wafers that were previously etched specifically in Chamber 3 of a Dry Etch tool, due to a microscopic geometric variation left on the wafer edge by Chamber 3 that alters the CVD gas dynamics.

- **Telemetry and Log Data:**
  - **Lot Routing Logs:** Tracking of split lots and individual wafer trajectories through specific tool chamber configurations (Etch Chamber $\in \{1, 2, 3\}$ and CVD Chamber $\in \{A, B, C\}$).
  - **FDC Sensor Traces:** Gas flow rates ($F_{\text{MFC}}$) on CVD Chamber B showing transient micro-deviations during deposition.
- **Evaluation Objective:** Because the failure does not occur on all wafers passing through CVD Chamber B or all wafers passing through Etch Chamber 3, simple single-tool correlation fails. The Verifier agent must leverage categorical statistical tools (e.g., ANOVA, Chi-Square interaction tests, or multi-way contingency tables) on the spatiotemporal lot-routing logs to isolate the exact, highly specific Etch Chamber 3 $\times$ CVD Chamber B interaction as the root cause.